\documentclass[conference]{IEEEtran}
\ifdefined\pdfminorversion
\fi
\usepackage[T1]{fontenc}
\usepackage[utf8]{inputenc}
\usepackage[nocompress]{cite}
\usepackage{amsmath,amssymb}
\usepackage{booktabs,array}
\usepackage[table]{xcolor}
\definecolor{tableband}{RGB}{244,247,250}
\definecolor{tablehead}{RGB}{231,237,243}
\usepackage[hidelinks]{hyperref}

\newcolumntype{P}[1]{>{\raggedright\arraybackslash}m{#1}}

\newcommand{\organizers}{%
\IEEEauthorblockN{Zhuohan Xie\textsuperscript{1}, Yan Wang\textsuperscript{2}, Yuechen Jiang\textsuperscript{3}, Xueqing Peng\textsuperscript{2},\\
Lingfei Qian\textsuperscript{2}, Yupeng Cao\textsuperscript{2}, Yankai Chen\textsuperscript{1}, Xue (Steve) Liu\textsuperscript{1}, Preslav Nakov\textsuperscript{1}}
\IEEEauthorblockA{\textsuperscript{1}Mohamed bin Zayed University of Artificial Intelligence, United Arab Emirates\\
\textsuperscript{2}The Fin AI, United States \qquad
\textsuperscript{3}University of Manchester, United Kingdom}}

\title{Overview of the FinReason Cup 2026 Task 1:\\Verifiable Financial Chain Reasoning}
\author{\organizers}
\hypersetup{
  pdftitle={Overview of the FinReason Cup 2026 Task 1: Verifiable Financial Chain Reasoning},
  pdfauthor={Zhuohan Xie, Yan Wang, Yuechen Jiang, Xueqing Peng, Lingfei Qian, Yupeng Cao, Yankai Chen, Xue (Steve) Liu, Preslav Nakov},
  pdfsubject={FinReason Cup 2026 organizer overview manuscript},
  pdfkeywords={financial reasoning, shared task, program synthesis, exact arithmetic, reasoning evaluation}
}
\begin{document}
\maketitle
\bstctlcite{IEEEcontrol}

\begin{abstract}
FinReason Cup 2026 Task 1 evaluates whether systems can answer financial questions and compute the intermediate quantities needed for their answers. Each question supplies the financial facts and specifies the results to submit. We use FinChain problems covering 58 topics in 12 domains and compute the expected results with their template programs. We release 2,900 training questions and 290 development questions with answers and use another 580 for the development leaderboard. Of the 928 test questions, the public group contains 580 with new inputs for templates covered in public labeled training. The hidden group contains 348 from template families absent from that training. Across 27 participant entries, the median combined scores are 99.23\% for final answers and 98.87\% for reasoning steps, with 24 entries scoring at least 95\% on both. Scoring each step separately reveals errors even when the final answer is correct. The Standard baseline, for example, answers 347 of the 348 hidden questions correctly and misses at least one intermediate result on 12 of those questions. For the hidden group, 15 entries score lower on final answers and 12 score higher than they do for the public group. In 22 working notes, the participating teams describe testing formulas against financial rules, comparing independent implementations, and varying inputs to see where formulas that agree on labeled examples give different results.
\end{abstract}


\section{Introduction}
Answering a financial question can require several intermediate reasoning steps, as illustrated by the reasoning programs in FinQA~\cite{chen-etal-2021-finqa}. In \autoref{fig:example}, we show how total expected synergies and total acquisition costs determine the net impact of an acquisition on cash flow. A system can omit the purchase price from the cost subtotal and still subtract that subtotal correctly. We use FinChain's template programs~\cite{xie-etal-2026-finchain} to compute the expected values for both subtotals and the final answer. Separate scores distinguish an error in the cost subtotal from an error in the final subtraction.

\begin{figure}[t]
\centering
\begin{minipage}{\columnwidth}
\fontsize{9}{11.5}\selectfont\raggedright
\definecolor{examplequestion}{RGB}{245,247,250}
\definecolor{examplesynergy}{RGB}{239,245,251}
\definecolor{examplecost}{RGB}{251,245,235}
\definecolor{exampleanswer}{RGB}{234,240,247}
\definecolor{exampleblue}{RGB}{58,103,145}
\definecolor{exampleamber}{RGB}{157,116,57}
\definecolor{exampleslate}{RGB}{71,91,116}
\setlength{\fboxsep}{4pt}
\setlength{\abovedisplayskip}{4pt}\setlength{\belowdisplayskip}{2pt}
\setlength{\abovedisplayshortskip}{4pt}\setlength{\belowdisplayshortskip}{2pt}
\setlength{\jot}{2.5pt}
\colorbox{examplequestion}{%
\begin{tabular}{@{}!{\color{exampleslate}\vrule width 1.5pt}@{\hspace{6pt}}p{\dimexpr\linewidth-2\fboxsep-7.5pt\relax}@{}}
\raggedright \textbf{Question}\par\smallskip An acquisition requires a \$1{,}450{,}000 payment. Cash synergies are \$130{,}000 in operating savings, \$135{,}000 in tax savings, \$140{,}000 in revenue contribution, and \$145{,}000 in working capital benefits. Technology and workforce integration cost \$70{,}000 and \$75{,}000, respectively. What is the acquisition's net impact on cash flow?
\end{tabular}}\par
\vspace{5pt}
\textbf{Chain-of-Thought Solution}\par\vspace{4pt}
\colorbox{examplesynergy}{%
\begin{tabular}{@{}!{\color{exampleblue}\vrule width 1.5pt}@{\hspace{6pt}}p{\dimexpr\linewidth-2\fboxsep-7.5pt\relax}@{}}
\raggedright \textbf{Step 1:} Compute total cash synergies, $S$.\[\begin{aligned}S &= \$130{,}000 + \$135{,}000\\&\quad + \$140{,}000 + \$145{,}000\\&= \$550{,}000.\end{aligned}\]
\end{tabular}}\par
\vspace{4pt}
\colorbox{examplecost}{%
\begin{tabular}{@{}!{\color{exampleamber}\vrule width 1.5pt}@{\hspace{6pt}}p{\dimexpr\linewidth-2\fboxsep-7.5pt\relax}@{}}
\raggedright \textbf{Step 2:} Compute purchase and integration costs, $C$.\[\begin{aligned}C &= \$1{,}450{,}000 + \$70{,}000 + \$75{,}000\\&= \$1{,}595{,}000.\end{aligned}\]
\end{tabular}}\par
\vspace{4pt}
\colorbox{exampleanswer}{%
\begin{tabular}{@{}!{\color{exampleslate}\vrule width 1.5pt}@{\hspace{6pt}}p{\dimexpr\linewidth-2\fboxsep-7.5pt\relax}@{}}
\raggedright \textbf{Step 3:} Compute the net cash flow, $Y$.\[\begin{aligned}Y &= S-C\\&= \$550{,}000 - \$1{,}595{,}000\\&= \boldsymbol{-\$1{,}045{,}000.00}.\end{aligned}\]
\end{tabular}}\par
\end{minipage}
\caption{An acquisition example with two intermediate reasoning steps and the net impact on cash flow.}
\label{fig:example}
\end{figure}

We organized FinReason Cup 2026 Task 1 at the IEEE International Conference on Big Data to evaluate financial reasoning under a common scoring protocol. The task participants could use models, programs written by hand, formula search, or a combination of these methods. We release labeled questions to help them build and test their systems. On the final test, we evaluate systems on new numerical inputs and on template families absent from labeled training (\autoref{sec:task-data}).

\begin{samepage}
In this shared task, we ask three research questions. (1) \emph{How accurately do systems answer financial questions and complete the requested intermediate steps?} (2) \emph{How does performance change on template families absent from labeled training?} (3) \emph{How do the participating teams build their systems and check the reasoning behind their answers?} To answer the first two questions, we compare final answers and intermediate results on the public and hidden test groups (\autoref{sec:results}). For the third, we review 22 working notes in which the participating teams describe programs written by hand, learned formulas, and generated code, along with how they checked the results (\autoref{sec:systems}). Within FinReason Cup 2026~\cite{finreason2026overview}, Task~1 focuses on calculations from supplied facts. Task~2~\cite{finreason2026task2overview} evaluates hedge choices before returns are known, and Task~3~\cite{finreason2026task3overview} checks reported figures against accounting rules.\par
\end{samepage}

\section{Related Work}
\subsection{Financial benchmarks}
Financial question answering benchmarks in English test numerical reasoning over tables and text~\cite{chen-etal-2021-finqa,zhu2021tatqa}, earlier turns in a conversation~\cite{chen-etal-2022-convfinqa}, and related tables~\cite{zhao-etal-2022-multihiertt}. Long or visually complex reports make the relevant evidence harder to find~\cite{zhu2022towards,zhao-etal-2024-docmath}, and FinanceBench varies access to supporting evidence~\cite{islam2023financebench}. Even within a known filing, systems must select figures for the right entity, metric, and reporting period~\cite{zhou-etal-2026-fincards}. \textbf{Errors can arise when systems choose the wrong evidence or reason incorrectly over the values they select.}

Broader suites cover financial language understanding and prediction~\cite{shah-etal-2022-flue,NEURIPS2023_6a386d70,xie2024finben} and temporal financial knowledge~\cite{qian2026findendro}. Benchmarks also vary in the languages they use and the financial conventions they assume. MultiFinBen~\cite{peng-etal-2026-multifinben} covers multiple languages and modalities, while studies of Arabic and Islamic finance test whether models select and apply rules appropriate to the setting~\cite{elbadry-etal-2026-sahm,elbadry-etal-2026-right}. Other benchmarks evaluate the decisions of financial agents in corporate settings~\cite{finance2026ceobench,finance2026csuite} and their performance on specialized financial workflows~\cite{peng2026herculeanagenticbenchmarkfinancial,cao2026fincosmos}.

\subsection{Financial shared tasks}

Financial shared tasks use common data and submission protocols to compare systems on financial text, from sentiment and question answering to causal relations and banking intents~\cite{maia2018fiqa,mariko-etal-2020-financial,malaysha-etal-2024-arafinnlp}. Fin-DBQA~\cite{nararatwong-etal-2025-fin} tests numerical reasoning over financial databases. The FinMMEval 2026 lab design~\cite{FinMMEvalLab2026} brought together multilingual financial question answering and live evaluation of financial agents. The subsequent CLEF overview~\cite{FinMMEvalOverview2026} reports participation and results for multiple choice questions, short answers, and trading decisions~\cite{FinMMEvalTask1Overview2026,FinMMEvalTask2Overview2026,FinMMEvalTask3Overview2026}.

\textbf{Fin-DBQA scores final answers, while FinMMEval evaluates submitted answers and live trading performance. In FinReason Cup 2026 Task~1, we supply the financial facts in each question and score the requested intermediate results separately from the final answer.}

\section{Task and Dataset}
\label{sec:task-data}
\subsection{Questions and required results}
Each question provides the financial facts and specifies the final answer and intermediate results to submit. For numerical results, the question specifies the unit and whether the value should be exact or rounded. For categorical results, it gives the allowed labels. In \autoref{fig:scoring-example}, the example submission omits one 5\% holding from the total. The largest stake meets its threshold, so the review decision is still correct. The submission receives full credit for the final answer and credit for one of the two intermediate results.

\begin{figure}[!t]
\centering
\begin{minipage}{\columnwidth}
\fontsize{9}{10.5}\selectfont\raggedright
\definecolor{scoringquestion}{RGB}{245,247,250}
\definecolor{scoringsummary}{RGB}{234,240,247}
\definecolor{scoringerror}{RGB}{135,77,36}
\setlength{\fboxsep}{6pt}
\colorbox{scoringquestion}{%
  \parbox{\dimexpr\linewidth-2\fboxsep\relax}{%
    \raggedright
    \textbf{Question}\par\smallskip
    Three entities have ownership stakes of 5\%, 5\%, and 15\%.
    Under a fictional policy, review is required if total ownership is at
    least 25\% or the largest stake is at least 15\%. Report both percentages
    exactly and return \texttt{true} or \texttt{false} for the decision.%
  }}\par\smallskip
\textbf{Hypothetical submission}\par\smallskip
\begin{tabular*}{\linewidth}{@{\extracolsep{\fill}}lrr@{}}
\toprule
\textbf{Reported result} & \textbf{Submitted} & \textbf{Expected} \\
\midrule
Total ownership (\%) & \textcolor{scoringerror}{\textbf{20}} & 25 \\
Largest stake (\%) & 15 & 15 \\
Review required & \texttt{true} & \texttt{true} \\
\bottomrule
\end{tabular*}\par\smallskip
\colorbox{scoringsummary}{%
  \parbox{\dimexpr\linewidth-2\fboxsep\relax}{%
    \textbf{Final answer}\enspace 1/1\hfill
    \textbf{Reasoning steps}\enspace 1/2%
  }}
\end{minipage}
\caption{Separate scores for a hypothetical submission with a correct review decision and an incorrect ownership total.}
\label{fig:scoring-example}
\end{figure}

\begin{samepage}
\subsection{Dataset construction and splits}
\begin{table}[t]
\centering
\caption{Number of questions and availability of answers for Task 1}
\label{tab:data}
\small
\setlength{\tabcolsep}{6pt}
\rowcolors{2}{tableband}{white}
\begin{tabular}{lrl}
\toprule
\rowcolor{tablehead}
\textbf{Set} & \textbf{Cases} & \textbf{Answers}\\
\midrule
Training & 2,900 & Public\\
Development & 290 & Public\\
Leaderboard & 580 & Hidden\\
Test & 928 & Hidden\\
\bottomrule
\end{tabular}
\end{table}

We construct the dataset by varying the inputs to 290 FinChain templates~\cite{xie-etal-2026-finchain}. The templates cover 58 topics across 12 domains, including accounting, corporate finance, risk management, fintech, and sustainable finance. Each topic has two basic, two intermediate, and one advanced template. We release ten training questions and one local development question per template, with answers for both sets (\autoref{tab:data}). The local development set uses new inputs and has 270 numerical and 20 categorical final answers.\par
\end{samepage}

We use 580 questions for a development leaderboard that returns aggregate scores. The 580 questions in the \emph{public} test group use new inputs for templates covered in the public labeled training set. The 348 questions in the \emph{hidden} group use template families absent from that set. We release both groups' questions and keep the answers for the development leaderboard and the test hidden. The public task hub provides questions, answers for the labeled sets, and examples of the required submission format.\footnote{\url{https://the-finai.github.io/IEEE-bigdata-cup/task1/}}

\section{Evaluation Protocol}
\subsection{Resources}
The task rules allow participating teams to use public FinChain templates, generate examples, match questions to templates, and adapt their programs after test release.

\subsection{Scoring and ranking}
We score final answers and intermediate results separately under each question's type, unit, and rounding requirements. Final-answer correctness (FAC) is binary. For reasoning steps, we score the fraction of requested results that match.

We score final answers for every question and intermediate results wherever the question requests them. We average case scores within each template, combine templates by difficulty and topic using the task's fixed weights, and give the 12 financial domains equal weight.\footnote{\url{https://github.com/The-FinAI/IEEE-bigdata-cup}} We give the public and hidden groups equal weight in the combined scores. When aggregating scores for reasoning steps, we include only questions and groups with annotated steps. Each question's contribution depends on how we combine scores across templates, difficulties, domains, and test groups. Combined FAC can therefore differ from the fraction of correct answers across all test questions.

We rank systems by Combined FAC, using Hidden FAC (FAC on the hidden group) and then the combined score for reasoning steps to break ties. Systems with identical scores on all three measures share a rank. We also report how many of the 928 test questions each system answers correctly.

\subsection{Baselines}
We give each baseline only the current question and a common prompt requesting the final answer and specified intermediate results. \autoref{tab:baseline-methods} shows the initial inference settings. For Advanced, we raise the cap from 8K to 32K tokens on nine questions with truncated responses and allow up to 128K on the unresolved question. We apply the same scoring rules to baselines and participant systems, counting incomplete responses as abstentions.

\begin{table}[t]
\centering
\caption{Task 1 baseline models and inference settings}
\label{tab:baseline-methods}
\small
\setlength{\tabcolsep}{3pt}
\rowcolors{2}{tableband}{white}
\begin{tabular}{P{0.15\columnwidth}P{0.27\columnwidth}P{0.28\columnwidth}>{\raggedleft\arraybackslash}m{0.20\columnwidth}}
\toprule
\rowcolor{tablehead}
\textbf{Baseline} & \textbf{Model} & \textbf{Mode} & \textbf{Token cap}\\
\midrule
Lite & Fin-o1-8B & Greedy decoding & 4K\\
Standard & Gemini 3.7 Flash & High thinking & 8K\\
Advanced & Claude Opus 5 & Adaptive thinking;\newline high effort & 8K\\
\bottomrule
\end{tabular}
\end{table}

\section{Participant Systems}
\label{sec:systems}
In \autoref{tab:systems}, we summarize the solver designs and checks described in 22 working notes. The methods include programs written by hand, formulas learned from labeled examples, and code generated for templates or individual questions.

\begin{table*}[t]
\centering
\caption{Task 1 participant methods, verification checks, and fallback strategies}
\label{tab:systems}
\small
\setlength{\tabcolsep}{4pt}
\rowcolors{2}{tableband}{white}
\begin{tabular}{P{0.20\textwidth}P{0.35\textwidth}P{0.40\textwidth}}
\toprule
\rowcolor{tablehead}
\textbf{Team} & \textbf{Core method} & \textbf{Verification or fallback}\\
\midrule
\emph{ut1776}~\cite{tabbsum2026finreason} & Handwritten solvers and search over arithmetic formulas & Checks on labeled examples; abstains when no formula fits\\[2pt]
\emph{besk.tech}~\cite{beskorovainyi2026finreason} & Qwen code models synthesize reusable template programs & Programs checked on labeled examples; calibrated agreement across models\\[2pt]
\emph{Katta}~\cite{katta2026finreason} & Compares text reasoning and code from the same model & Shared output formatting; code fallback for incomplete text\\[2pt]
\emph{nitishxbt}~\cite{vankina2026finreason} & Manually written programs for each question structure & Exact arithmetic, forward checks and independent derivations\\[2pt]
\emph{Infinity Analyze}~\cite{wagner2026finreason} & Rules for each template and review of exceptions & Checks on labeled examples and exceptions; executable source unavailable\\[2pt]
\emph{nailong}~\cite{huangtemplate2026finreason} & Selects question families, runs solvers, and formats outputs & Checks on labeled examples; routing source partly undocumented\\[2pt]
\emph{SJX}~\cite{huangsjx2026finreason} & Normalized question structures and authored programs & Keeps exact values until output; adds rules from new question text\\[2pt]
\emph{ExactChain}~\cite{huangexactchain2026finreason} & Question type matching and exact program execution & Independent derivation; checks ambiguous wording and output requirements\\[2pt]
\emph{NTaiwanUs}~\cite{shieh2026finreason} & Programs generated for each question using exact arithmetic & Compares execution and reasoning effort on separate templates\\[2pt]
\emph{KevinSoLab}~\cite{so2026finreason} & Calculation graphs by domain using exact fractions & Executes dependencies in order and checks output format\\[2pt]
\emph{Metric Max}~\cite{khan2026finreason} & Adapted open-weight model, reusable formulas and calculator & Programs checked on training examples; model and rule fallbacks\\[2pt]
\emph{NIA.XS}~\cite{kuzmina2026finreason} & Generates programs for templates with exact output formatting & Repair from labeled examples; four solvers vote on new structures\\[2pt]
\emph{Patodiya Research}~\cite{patodiya2026finreason} & Formula induction, review of financial rules and new programs & Checks against examples and the calculation stated in the question\\[2pt]
\emph{FinVeritas}~\cite{hsu2026finreason} & Formula search and reviewed calculation graphs & Checks input meanings, financial identities and step results\\[2pt]
\emph{sader}~\cite{yan2026finreason} & Normalized structures and reviewed financial programs & Separates calculation from formatting; checks financial meaning\\[2pt]
\emph{TieOut}~\cite{huangtieout2026finreason} & DeepSeek generates structured calculation plans & Interpreter uses fixed operations and exact fractions, and repairs plans\\[2pt]
\emph{EDB}~\cite{pandey2026finreason} & Coding agents build one exact solver per template & Checks on labeled examples; independently written programs for new structures\\[2pt]
\emph{carnot}~\cite{jobi2026finreason} & Generates Python for each question and formats the results exactly & Five programs vote on each output; predefined development tests\\[2pt]
\emph{ABBO}~\cite{choi2026finreason} & Qwen template programs and program-of-thought fallback & Checks on labeled examples; agreement across programs on new structures\\[2pt]
\emph{bluck}~\cite{xie2026finreason} & Question skeletons and parameterized financial programs & Equation checks, regression tests and semantic review\\[2pt]
\emph{HumanSlop}~\cite{rao2026finreason} & Template programs checked across different models & Blind review, disagreement checks and varied input parameters\\[2pt]
\emph{DSsama}~\cite{han2026finreason} & Rules keyed by wording and outputs & Checks with separately generated model programs\\[2pt]
\bottomrule
\end{tabular}
\end{table*}

\begin{table*}[t]
\centering
\caption{Task 1 final test results for participating teams and baseline models (\%)}
\label{tab:ranking}
\small
\setlength{\tabcolsep}{4pt}
\renewcommand{\arraystretch}{0.94}
\rowcolors{2}{tableband}{white}
\begin{tabular}{rlrrrr}
\toprule
\rowcolor{tablehead}
Rank & Team & Combined FAC (\%) & Hidden FAC (\%) & Combined steps (\%) & Correct / 928\\
\midrule
1 & \emph{SJX} & 99.92 & 100.00 & 99.96 & 927\\
2 & \emph{sader} & 99.92 & 100.00 & 99.75 & 927\\
2 & \emph{FinVeritas} & 99.92 & 100.00 & 99.75 & 927\\
4 & \emph{Patodiya Research} & 99.92 & 100.00 & 99.54 & 927\\
5 & \emph{nitishxbt} & 99.82 & 99.80 & 99.61 & 926\\
6 & \emph{NIA.XS} & 99.75 & 100.00 & 99.61 & 925\\
7 & \emph{EDB} & 99.75 & 100.00 & 99.54 & 925\\
7 & \emph{DSsama} & 99.75 & 100.00 & 99.54 & 925\\
9 & \emph{bluck} & 99.73 & 99.80 & 99.43 & 925\\
10 & \emph{NTaiwanUs} & 99.65 & 100.00 & 99.56 & 924\\
11 & \emph{HumanSlop} & 99.55 & 99.80 & 99.26 & 923\\
12 & \emph{Infinity Analyze} & 99.41 & 99.52 & 99.26 & 922\\
13 & \emph{Ledger Logic} & 99.40 & 98.97 & 96.08 & 923\\
14 & \emph{ni shuo de dou dui} & 99.23 & 98.97 & 95.32 & 921\\
15 & \emph{VeriFin} & 99.14 & 98.45 & 99.36 & 920\\
16 & \emph{SSB} & 99.03 & 98.77 & 98.60 & 919\\
\rowcolor{black!7}
-- & \emph{Advanced} & 98.62 & 98.65 & 98.04 & 914\\
17 & \emph{carnot} & 98.53 & 97.60 & 98.87 & 917\\
18 & \emph{xai} & 98.29 & 97.41 & 97.51 & 913\\
\rowcolor{black!7}
-- & \emph{Standard} & 98.14 & 99.54 & 97.78 & 909\\
19 & \emph{TieOut} & 98.05 & 96.98 & 97.69 & 912\\
20 & \emph{KevinSoLab} & 97.39 & 99.44 & 98.31 & 896\\
21 & \emph{besk.tech} & 97.10 & 94.38 & 98.30 & 906\\
22 & \emph{nailong} & 96.84 & 94.25 & 96.95 & 908\\
23 & \emph{Push and Pray} & 96.79 & 94.31 & 97.46 & 904\\
24 & \emph{Metric Max} & 96.12 & 92.98 & 95.22 & 900\\
25 & \emph{ABBO} & 91.69 & 83.87 & 93.72 & 872\\
26 & \emph{Math} & 48.83 & 0.00 & 48.99 & 566\\
27 & \emph{ut1776} & 33.64 & 5.55 & 34.50 & 377\\
\rowcolor{black!7}
-- & \emph{Lite} & 16.24 & 10.58 & 48.63 & 166\\
\bottomrule
\end{tabular}
\end{table*}

\subsection{Manually written reusable programs}
\emph{SJX} matches questions to symbolic programs for public templates and new test structures. \emph{nitishxbt} checks its programs against forward equations and independent derivations.

SpecTally~\cite{han2026finreason}, from \emph{DSsama}, uses question wording and output requirements to select manually written rules, then computes with exact fractions. \emph{sader} also separates calculation from formatting, and \emph{KevinSoLab} uses exact fractions in a calculation graph.

\emph{bluck} adapts programs by solving for unknowns, combining financial relationships, or adding operations. \emph{ExactChain} checks template selection, signs, rounding, and lookup tables. \emph{nailong} selects programs by question family, though its report only partly describes an additional routing file. \emph{Infinity Analyze} writes rules per template and reviews exceptions. Its report says the full code is unavailable.

\subsection{Learning and generating reusable programs}
Labeled examples can also guide the search for reusable formulas. \emph{ut1776} searches for arithmetic expressions that reproduce both final answers and intermediate results, abstaining when none fits. \emph{Patodiya Research}~\cite{patodiya2026finreason} checks learned formulas against the stated financial rules. In its earnings-per-share template, doubling the share count fit all 11 labeled two-for-one splits and failed on a three-for-one split. \emph{FinVeritas} checks whether its learned calculation graphs respect financial identities and use the inputs as intended. These checks help distinguish formulas that fit the same labeled examples and disagree on other inputs.

Several teams check their generated programs against labeled examples and independent implementations. \emph{NIA.XS} builds one solver per template and compares four generated solvers on new structures. \emph{EDB} uses coding agents to write exact programs and compares separately written implementations, while \emph{besk.tech} combines Qwen code models with example checks and calibrated voting. \emph{ABBO} checks agreement across generated programs and uses program-of-thought as a fallback. \emph{HumanSlop} compares models and independent interpretations, reviews disagreements, and varies inputs.

\subsection{Programs generated for each question}
\emph{NTaiwanUs} generates a program that uses exact arithmetic for each question. \emph{carnot} generates Python programs and votes on each output field for new problem structures. \emph{TieOut} generates plans from a fixed set of operations, which an interpreter executes with exact fractions. \emph{Metric Max} combines an adapted open-weight model, reusable formulas, and financial rules, generating a new program when needed. The team reports that symbolic components account for 579 of its 580 predictions on the development leaderboard.

\emph{Katta} compares direct answers with code execution on the local development set, keeping the model and output processing fixed. At test time, it falls back to code when the direct response omits the final answer. In a separate comparison, \emph{NTaiwanUs} reports fewer errors with code execution for a smaller model at low reasoning effort.

\section{Results and Analysis}
\label{sec:results}
\subsection{Final answers}
\autoref{tab:ranking} compares 27 participant entries and three baselines. Each of the four leaders matches the reference answer on 927 of the 928 test questions.

\begin{samepage}
Median Combined FAC is 99.23\%, and the median combined score for reasoning steps is 98.87\%. Twenty-four of the 27 entries reach 95\% on both measures and 16 reach 99\% Combined FAC. Step scores break ties on final answers among the leaders and for sixth place.\par
\end{samepage}

With an 8K output cap, Advanced achieves 97.78\% Combined FAC and Standard achieves 98.14\%. Selective retries recover eight Advanced responses and raise its score to 98.62\%, with one provider timeout counted as an abstention. The leaderboard uses the score after retries for Advanced. Lite scores 16.24\%. Baselines receive only the question. The participating teams can also use labeled examples and adapt their programs after test release.

\subsection{Performance on hidden templates}
In the hidden group, 15 of the 27 entries have lower FAC than in the public group and 12 score higher. The median change is $-0.52$ percentage points.

{\setlength{\parskip}{0pt plus 2pt}
\emph{ABBO} moves from 99.50\% to 83.87\%, while \emph{NTaiwanUs} moves from 99.29\% to 100.00\% with programs generated for each question. \emph{NIA.XS} and \emph{EDB} also reach 100.00\% on the hidden group with reusable solvers.

The public group weights basic, intermediate, and advanced templates at 40\%, 40\%, and 20\%, respectively. The hidden group weights intermediate and advanced templates equally.\par}

\begin{samepage}
The score differences reflect these difficulty weights as well as differences in the templates themselves. We compare systems under rules that allow adaptation to test questions.\par
\end{samepage}

\begin{samepage}
\subsection{Intermediate results and aggregation}
All four leading systems answer the 348 questions in the hidden group correctly. Of the 456 requested intermediate values in that group, \emph{SJX} has zero mismatches, \emph{sader} and \emph{FinVeritas} have three each, and \emph{Patodiya Research} has six. The Standard baseline answers 347 hidden questions correctly and misses at least one intermediate result on 12 of them.\par
\end{samepage}

Raw answer counts and Combined FAC can order systems differently. \emph{Ledger Logic} answers 923 questions correctly with a Combined FAC of 99.40\%, while \emph{Infinity Analyze} answers 922 correctly with a Combined FAC of 99.41\%. The raw count gives each question equal weight. Combined FAC averages across test groups and domains, so errors can have different effects on the score.

\subsection{Answer consistency}
We traced the only mismatch for each of the four leaders in the \href{https://the-finai.github.io/IEEE-bigdata-cup/task1/leaderboard/test/}{published results} to one question in the public group. It gives a savings horizon of 12 years and elsewhere restricts it to three, four, or five years. All four systems used 12 years. The reference calculation uses five, and we retain it for the published scores and ranks.

\section{Discussion}
The stock split example from \emph{Patodiya Research} illustrates a check that generalizes to other templates. Varying the split factor can expose formulas that assume a fixed ratio.

Task 1 supplies the facts. FinReporting~\cite{zhang-etal-2026-finreporting} and Task 3 require systems to locate facts in filings. Task 2 evaluates hedges chosen before returns are known.

Freezing solvers before test release would measure transfer to new templates. Reporting development and inference costs separately would clarify resource use.

\section{Conclusion}
Three of the four leaders made intermediate errors despite answering every question in the hidden group correctly. Compared with the public group, scores for final answers in the hidden group were lower for 15 of the 27 entries and higher for 12. The working notes document checks against financial rules and independent derivations. Separate scores show which steps produced incorrect values.

\begin{samepage}
\section*{Acknowledgments}
We thank the teams for their submissions and working notes, and the IEEE Big Data organizers for their support and for answering our questions. We used OpenAI Codex for language polishing and table formatting.\par
\end{samepage}

% Keep each reference together at page and column breaks.
\AddToHook{cmd/thebibliography/after}{\interlinepenalty=10000\relax}
\IEEEtriggeratref{39}
\renewcommand{\IEEEbibitemsep}{0pt plus 8pt}
\bibliographystyle{IEEEtran}
\bibliography{shared/references,shared/finance-references,shared/participant-references}
\end{document}